\documentclass[letterpaper,10pt,conference]{ieeeconf}
\IEEEoverridecommandlockouts
\ifdefined\pdfglyphtounicode
  \pdfglyphtounicode{summationtext}{2211 FE01}
  \pdfglyphtounicode{summationdisplay}{2211 FE02}
  \pdfglyphtounicode{parenleftbig}{0028 FE01}
  \pdfglyphtounicode{parenrightbig}{0029 FE01}
  \pdfglyphtounicode{vextenddouble}{20E6}
\fi
\usepackage[T1]{fontenc}
\usepackage{amsmath,amssymb}
\usepackage{graphicx}
\usepackage{indentfirst}
\usepackage{booktabs}
\usepackage{array,colortbl}
\usepackage{cite}
\usepackage{xcolor}
\definecolor{stbg}{gray}{0.92}
\definecolor{grpbg}{gray}{0.955}
\newcommand{\cmark}{$\checkmark$}
\newcommand{\xmark}{$\times$}
\makeatletter
\let\NAT@parse\undefined
\makeatother
\usepackage[hidelinks]{hyperref}
\graphicspath{{imgs/}}

\hypersetup{
  pdftitle={ST-ICL: Spatiotemporal In-Context Learning from Demonstrations for Robotic Manipulation},
  pdfauthor={Yiding Tian, Yixiang Chen, Shixiong Xu, Changyuan Wen, Hongyuan Yu, Yan Huang},
  pdfkeywords={Learning from Demonstration, Deep Learning in Grasping and Manipulation}
}
\title{\LARGE\bf ST-ICL: Spatiotemporal In-Context Learning\\from Demonstrations for Robotic Manipulation}
\author{%
  \raisebox{-1.5pt}[0pt][0pt]{%
  \begin{tabular}{@{}c@{}}
  Yiding Tian$^{1}$,\enspace Yixiang Chen$^{3}$,\enspace Shixiong Xu$^{2}$,\enspace Changyuan Wen$^{2}$,\enspace Hongyuan Yu$^{2,*}$,\enspace Yan Huang$^{3,4,*}$\\[1pt]
  {\small $^{1}$Xiamen University\quad $^{2}$Xiaomi Corporation\quad $^{3}$University of Chinese Academy of Sciences\quad $^{4}$FiveAges}\\[-1pt]
  {\footnotesize $^{*}$\hspace{3.20pt}Corresponding authors.}%
  \end{tabular}}%
}

\begin{document}
\bstctlcite{sticl-bib-style}
\maketitle
\thispagestyle{empty}
\pagestyle{empty}

\begin{abstract}
Adapting robotic manipulation policies to new tasks often requires
additional data collection and training. In-context learning allows robots to
adapt to new tasks from a single demonstration without task-specific
training. However, extracting task-relevant information requires
understanding both the temporal structure and spatial content of the
demonstration. To address this challenge, we propose ST-ICL, a
spatiotemporal in-context learning approach that trains policies to
exploit demonstration context during execution. Specifically, Temporal Alignment
aligns the current execution stage with relevant demonstration
segments, and Motion-Guided Perception highlights motion-relevant
regions via optical flow. To evaluate in-context
generalization, we introduce RoboCasa-ICL, a benchmark covering novel
compositions of seen task components and unseen objects or placement targets.
ST-ICL achieves the best performance on both seen and unseen tasks,
reaching 28.9\% average success on unseen tasks, 7.3 percentage points
above the strongest baseline. In real-world Franka Research~3
experiments, it achieves 65.0\% success on unseen tasks, outperforming
$\pi_{0.5}$ (42.5\%).
\end{abstract}


\section{Introduction}
\label{sec:introduction}

Recently, vision-language-action (VLA) policies~\cite{rt2,openvla,pi0,pi05}
and world-action models (WAMs)~\cite{uwm,dreamzero,cosmospolicy} have achieved
strong performance on robotic manipulation tasks. However,
their success rates decline when they are transferred to new
tasks. The standard approach is to collect data for each new task and fine-tune
the model on it. This process is time-consuming and computationally expensive, and repeating it
for numerous unseen tasks is impractical.

In-context learning (ICL) offers an alternative. Across a wide range of
domains, a pretrained model can perform a new task by conditioning on a few
examples provided in its context at inference time, without
additional training~\cite{brown2020fewshot,wei2022chain,garg2022incontext}.
In robotics, the policy is typically given a demonstration of an unseen task as
context while it executes that task. Early work on one-shot imitation follows this
setting, using either meta-learning~\cite{finn2017oneshot} or policies
conditioned on the demonstration~\cite{duan2017oneshot,dasari2021transformers}.
More recent work extends this setting with policies that compress the
demonstration into context tokens~\cite{icrt,bpp,contextflow}. However, this
compression discards much of
the information in the demonstration, so its temporal and spatial structure
cannot be fully exploited.

The information a robot needs from a demonstration changes as the task
progresses, which raises two questions. First, \textbf{which segments of the
demonstration are relevant to the current stage?} They are the segments that
show the same interaction stage rather than those at the same time step, since
execution speed and trajectory length differ across executions. Second, \textbf{which visual information in the demonstration
should be retained?} We argue that it is the motion-relevant regions, since they
convey the interaction process and are informative for task execution.

\begin{figure*}[!t]
    \centering
    \vspace*{5pt}
    \includegraphics[width=\textwidth]{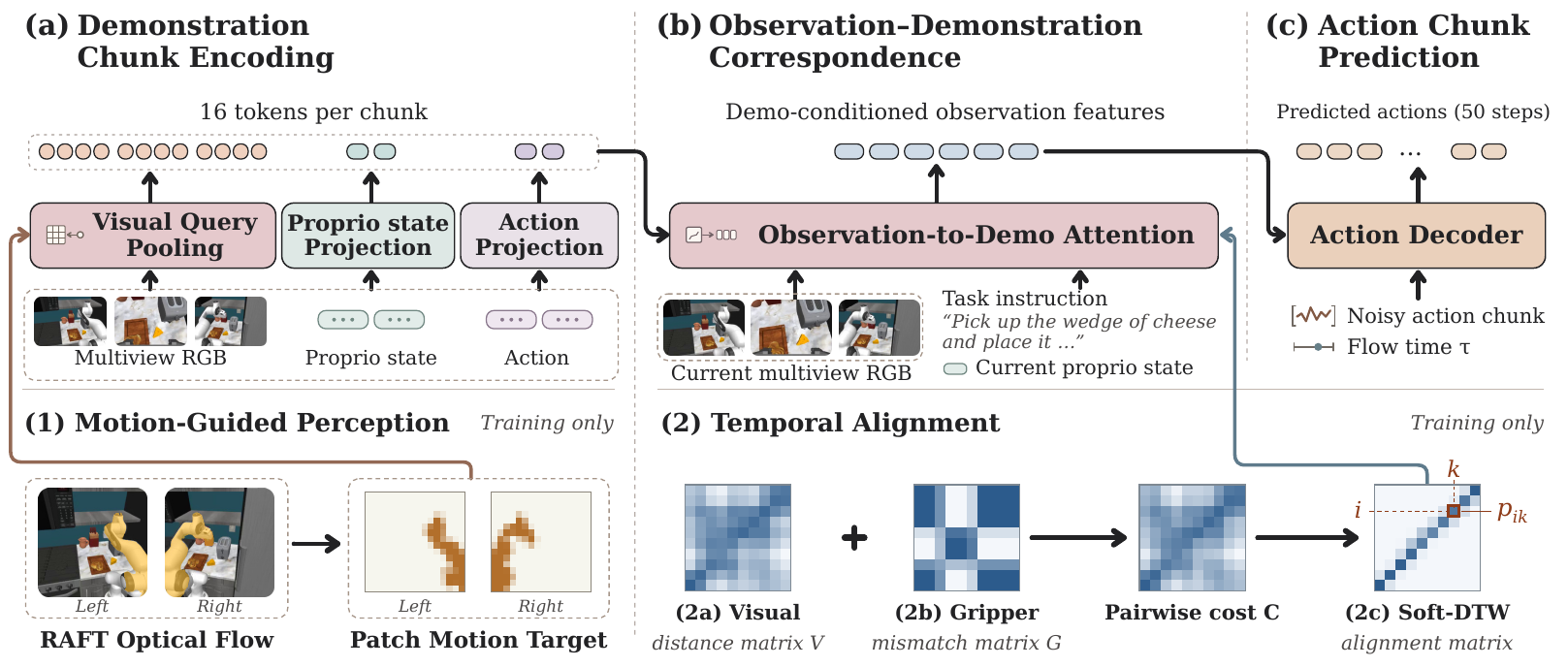}
    \caption{Overview of ST-ICL. The policy uses a single demonstration to predict the robot's next actions. (a) The encoder maps each demonstration chunk to visual, state, and action tokens. (b) Tokens for the current images, robot state, and instruction attend to the demonstration tokens. (c) A flow-matching action expert generates a 50-step action chunk. Two objectives guide attention only during training. (1) Motion-Guided Perception uses RAFT optical flow from the left and right views to supervise visual pooling in (a). (2) Temporal Alignment guides attention in (b) with the Soft-DTW alignment matrix $[p_{ik}]$ (2c), computed from a cost matrix $C$ that combines visual distance $V$ (2a) and gripper mismatch $G$ (2b).}
    \label{fig:st_icl_overview}
    \makeatletter
    \def\overviewpanellabel#1#2{\begingroup
      \edef\@currentlabel{\thefigure(#1)}\label{fig:overview-#2}\endgroup}
    \overviewpanellabel{1}{motion}
    \overviewpanellabel{2}{temporal}
    \overviewpanellabel{2a}{visual}
    \overviewpanellabel{2b}{gripper}
    \overviewpanellabel{2c}{alignment}
    \makeatother
\end{figure*}

To address both questions, we propose \textbf{ST-ICL} (Spatiotemporal
In-Context Learning; Fig.~\ref{fig:st_icl_overview}), which introduces two complementary components that improve how
the policy uses the demonstration.
\textbf{Temporal Alignment} aligns the current execution stage with the relevant
demonstration segments. It first builds soft correspondences between a training
trajectory and a demonstration of the same task, based on visual features and gripper
signals. These correspondences then serve as targets that direct the policy's attention to the demonstration
segments that match its current stage.
\textbf{Motion-Guided Perception} highlights motion-relevant regions in the
demonstration. It derives motion information from the optical flow between consecutive demonstration
frames and uses it to emphasize the moving regions of the demonstration images,
such as the robot arm and the object lifted by the gripper.
With these two components, the policy learns to identify the relevant
demonstration segments and the informative image regions according to the
current observation during execution.
Since both are applied only during training, ST-ICL generates actions at
inference time directly from the provided demonstration and the current observation.

To evaluate in-context generalization on diverse tasks and scenes, we build
\textbf{RoboCasa-ICL}, a benchmark based on RoboCasa~\cite{robocasa}. We design 10 seen tasks for training and two unseen settings of 10 tasks each:
novel compositions of seen task components, and unseen manipulated objects or
placement targets.
The tasks cover diverse object and target categories, and every task is
evaluated across many scenes whose initial object placements are highly randomized. The
first setting examines whether the policy can infer a novel task from the
demonstration when its components are familiar but their combination is new, and the second tests
whether it generalizes to out-of-distribution categories.

On RoboCasa-ICL, ST-ICL outperforms all baselines, achieving an average success
rate of 52.1\% on seen tasks and 28.9\% on unseen tasks, which are 10.0 and 7.3
percentage points above the strongest baselines. In real-world experiments on a
Franka Research~3 arm, it succeeds in 65.0\% of placements with held-out
objects, compared with 42.5\% for the strongest baseline, $\pi_{0.5}$.

Our contributions are summarized as follows:
\begin{itemize}
    \item We propose ST-ICL, a spatiotemporal in-context learning approach
    that integrates Temporal Alignment and Motion-Guided Perception to leverage
    the temporal structure and spatial content of a demonstration, with both
    components applied only during training.
    \item We build RoboCasa-ICL, a benchmark for in-context generalization that
    evaluates how a policy handles novel compositions of seen task components
    and unseen manipulated objects or placement targets, under randomized scene
    layouts.
    \item We evaluate ST-ICL on RoboCasa-ICL in simulation and in real-world
    experiments with a Franka Research~3 arm, where it yields the highest average success rates among
    the compared methods, with ablations examining the role of each component and of each demonstration input.
\end{itemize}

\section{Related Work}
\label{sec:related}

\subsection{Robotic Manipulation Policies}

Vision-language-action (VLA) policies predict robot actions from
visual observations and language instructions~\cite{rtx,geminirobotics,grootn1}.
Some predict discrete action
tokens~\cite{rt2,openvla}, while others generate continuous action sequences through flow
matching (e.g., $\pi_{0.5}$~\cite{pi05}).
World-action models (WAMs), such as DreamZero~\cite{dreamzero}, jointly predict robot actions and future
visual observations~\cite{gr1,lingbotva,covar,motus,flowwam,lyu2026learningskillshistoricalaction}, so that the training objective covers both the robot's
behavior and how the scene changes during
execution.
When transferred to a new task, some policies can be fine-tuned on task-specific
data~\cite{openvla}. Adapting to each additional task in this way can require further data
collection and training, which motivates adapting from a single demonstration
without further training.

\subsection{In-Context Learning in Robotics}

In-context learning (ICL) refers to a model's ability to perform a new task by conditioning on
examples provided at inference time, without additional
training~\cite{garg2022incontext}. This behavior has been widely demonstrated in large
language models prompted with a few examples~\cite{brown2020fewshot}, including worked reasoning examples~\cite{wei2022chain}.
In robotics, one-shot imitation adapts a robot policy to a new task from a
single demonstration, either through test-time gradient updates from a meta-learned initialization~\cite{finn2017oneshot} or
through attention between the demonstration and the current
observation~\cite{duan2017oneshot,dasari2021transformers}. Recent robot
policies use images, robot states, and actions from a demonstration
as a prompt~\cite{icrt,bpp}. ContextFlow~\cite{contextflow} compresses this prompt
into a fixed set of context tokens, and Zero-WAM~\cite{zerowam} uses a human demonstration video as its prompt.
In video representation learning, temporal cycle-consistency aligns frames across executions
of the same action~\cite{dwibedi2019temporal}. ST-ICL explicitly supervises which
demonstration segments and image regions the policy attends to.

\section{Method}
\label{sec:method}

\subsection{Problem Formulation}
\label{sec:problem}
Given a single demonstration of a task, the policy must perform that task
without updating its parameters. A demonstration
$\mathcal{D}=\{(I_i^{d},s_i^{d},a_i^{d})\}_{i=1}^{T_d}$ contains multiview
images, proprioceptive states, and actions. Given the current observation $o_t$, a language
instruction $\ell$, and $\mathcal{D}$, the policy predicts an action chunk
of $H=50$ steps, $A_t=(a_t,\ldots,a_{t+H-1})$:
\begin{equation}
    A_t \sim \pi_\theta(\,\cdot\mid o_t,\ell,\mathcal{D}).
\end{equation}

In training, each trajectory is paired with a demonstration from a different
episode of the same task. At test time, the demonstration comes from the
target task.

\subsection{Model Architecture}
\label{sec:architecture}
A demonstration is divided into consecutive chunks of 20 steps. For each chunk,
the frame encoder uses $N=4$ learnable queries per view to attend to patch
tokens from the first frame of each camera view. The three views yield 12 visual
tokens. Separate projections of the robot states and actions yield two tokens
each (Fig.~\ref{fig:st_icl_overview}(a)). We concatenate the 16 tokens per
chunk in temporal order across the demonstration. The current image tokens
and the prompt tokens encoding the instruction and robot state attend to the
demonstration tokens (Fig.~\ref{fig:st_icl_overview}(b)). A flow-matching
action expert~\cite{pi05} then generates the action chunk conditioned on the
observation and the demonstration context (Fig.~\ref{fig:st_icl_overview}(c)).

As the task progresses, the relevant demonstration segment changes, and only
part of each frame is informative. We address these two aspects with two auxiliary
training objectives. Temporal Alignment (Fig.~\ref{fig:overview-temporal})
supervises which demonstration chunk the model attends to, according to the
correspondence between its current stage and the demonstration. Motion-Guided
Perception (Fig.~\ref{fig:overview-motion}) supervises the visual compression
of demonstration frames to emphasize moving regions.

\subsection{Temporal Alignment}
\label{sec:temporal_alignment}

\begingroup
\makeatletter
\renewcommand{\thesubsubsectiondis}{(\Roman{subsubsection})}
\renewcommand{\subsubsection}{\@startsection{subsubsection}{3}{0pt}%
  {-1.5ex plus -.3ex}{.55ex}{\normalfont\normalsize\bfseries}}
\renewcommand{\paragraph}{\@startsection{paragraph}{4}{0pt}%
  {-1ex plus -.2ex}{.25ex}{\normalfont\normalsize\itshape}}
\makeatother
\subsubsection{Alignment matrix construction}
The time index is not a reliable indicator of task stage, since executions
differ in speed and length. We therefore construct an offline alignment matrix.
A training trajectory and a separate demonstration of the same task are split
into consecutive chunks. The entry $p_{ik}$ of the matrix gives the weight that
trajectory chunk $i$ places on demonstration chunk $k$
(Fig.~\ref{fig:overview-alignment}). It is computed by comparing the chunks in
frozen visual features and gripper state and aligning them with Soft-DTW, in three steps.

\paragraph*{(a) Visual distance matrix}
To align the chunks, we first measure their visual distance. In each camera
view $v$, a chunk is represented by the mean DINOv3~\cite{simeoni2026dinov3}
feature of its sampled frames, $f^{\mathrm{traj}}_{iv}$ for trajectory chunk $i$
and $f^{\mathrm{demo}}_{kv}$ for demonstration chunk $k$, and the distance
$V_{ik}=\frac{1}{N_v}\sum_{v}\big(1-\cos(f^{\mathrm{traj}}_{iv},f^{\mathrm{demo}}_{kv})\big)$
(Fig.~\ref{fig:overview-visual}) averages the cosine distance over the $N_v$
views; a smaller value indicates greater visual similarity.

\paragraph*{(b) Gripper mismatch matrix}
Visual similarity alone may match chunks from different stages, for example
the same object before grasping and after release, leading to incorrect
alignment. The gripper state separates such stages, so we add a gripper mismatch
matrix $G$. Each step has a gripper mode $g_t\in\{0,1\}$ (closed${}=1$, open${}=0$),
derived from the gripper command. The mismatch $G_{ik}=\bar g^{\mathrm{traj}}_i(1-\bar g^{\mathrm{demo}}_k)+(1-\bar g^{\mathrm{traj}}_i)\bar g^{\mathrm{demo}}_k$
is the expected disagreement of gripper mode between trajectory chunk $i$ and
demonstration chunk $k$ over the steps after the first gripper command
(Fig.~\ref{fig:overview-gripper}), where $\bar g^{\mathrm{traj}}_i$ and
$\bar g^{\mathrm{demo}}_k$ are the mean gripper modes of the two chunks. It is 0 when both chunks stay in the same mode and 1 when they stay in opposite modes. If
either chunk lies entirely before the first gripper command, we set $G_{ik}=0$,
so that only the visual distance applies.

\paragraph*{(c) Soft-DTW alignment matrix}
We fuse the visual distance matrix $V$ and the gripper mismatch matrix $G$ into a
cost matrix $C$, from which Soft-DTW yields the alignment matrix $[p_{ik}]$
(Fig.~\ref{fig:overview-alignment}):
\begin{equation}
 C_{ik}=\beta\,\frac{V_{ik}}{\sigma}+(1-\beta)\,G_{ik},
 \label{eq:alignment_target}
\end{equation}
where $\sigma$ is the median positive entry of $V$ and $\beta=0.8$ weights the
visual term against the gripper term. Soft-DTW~\cite{cuturi2017softdtw}
accumulates $C$ along monotonic paths from the first to the last chunk pair, which
keeps the chunks in temporal order, with a soft minimum of temperature
$\gamma=0.2$. The gradient of the accumulated cost with respect to $C_{ik}$ gives
the path occupancy $S_{ik}$, i.e., how strongly the low-cost paths pass through the pair $(i,k)$, and normalizing each row gives
$p_{ik}=S_{ik}/\sum_{j}S_{ij}$. Each row $p_i$ is thus a distribution over demonstration chunks, so a trajectory
chunk can correspond to several of them (Fig.~\ref{fig:soft_dtw_training_pair}).

\begin{figure}[!t]
    \centering
    \vspace*{5pt}
    \includegraphics[width=0.8\columnwidth]{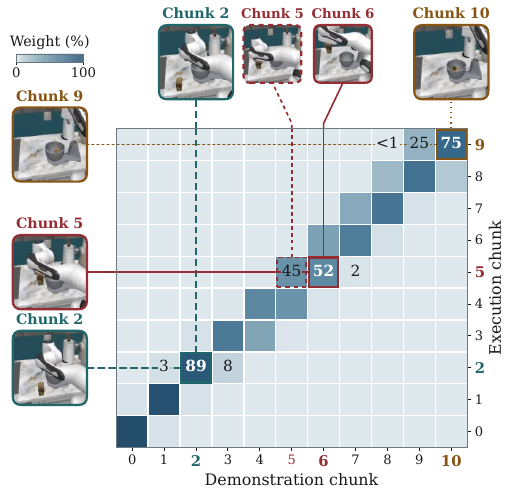}
    \caption{Soft-DTW alignment matrix $[p_{ik}]$ between two training episodes of placing bread in a stand mixer bowl, one used as the trajectory (vertical axis) and the other as its demonstration. Each row is the target distribution (\%) over demonstration chunks for one trajectory chunk. A row may concentrate on one chunk (89\% in row 2) or be shared between neighbors: red links mark the largest weights in row 5 (45\% and 52\%).}
    \label{fig:soft_dtw_training_pair}
\end{figure}

\begin{table*}[!t]
    \centering
    \vspace*{5pt}
    \footnotesize
    \setlength{\tabcolsep}{6pt}
    \renewcommand{\arraystretch}{1.38}
    \setlength{\aboverulesep}{0pt}\setlength{\belowrulesep}{0pt}
    \caption{Success rates (\%) on the 10 seen tasks of RoboCasa-ICL (mean $\pm$ SD across three evaluation seeds). Bold and underlined entries mark the best and second-best results in each row.}
    \label{tab:seen-tasks}
\providecolor{stbg}{gray}{0.92}
\providecolor{grpbg}{gray}{0.955}
    \resizebox{\textwidth}{!}{%
    \begin{tabular}{lcccccc>{\columncolor{stbg}}c}
        \toprule
        \rule{0pt}{3.2ex}& \multicolumn{3}{c}{\textit{VLA policies}} & \multicolumn{4}{c}{\textit{In-context learning methods}} \\[0.4ex]
        \cmidrule(lr){2-4}\cmidrule(l){5-8}
        \rule[-1.0ex]{0pt}{3.4ex}Task & $\pi_{0.5}$~\cite{pi05} & OpenVLA-OFT~\cite{kim2025oft} & GR00T N1.7~\cite{grootn17model} & ICRT~\cite{icrt} & BPP~\cite{bpp} & ContextFlow~\cite{contextflow} & \textbf{ST-ICL (ours)} \\
        \midrule
        Place cheese on bread & \underline{44.4}{\,\tiny$\pm$\,10.7} & 0.0{\,\tiny$\pm$\,0.0} & 20.0{\,\tiny$\pm$\,8.8} & 0.0{\,\tiny$\pm$\,0.0} & 22.2{\,\tiny$\pm$\,6.9} & \textbf{46.7}{\,\tiny$\pm$\,6.7} & \underline{44.4}{\,\tiny$\pm$\,9.6} \\
        Add an ice cube to coffee & 6.7{\,\tiny$\pm$\,3.3} & 0.0{\,\tiny$\pm$\,0.0} & \textbf{20.0}{\,\tiny$\pm$\,10.0} & 0.0{\,\tiny$\pm$\,0.0} & \underline{10.0}{\,\tiny$\pm$\,3.3} & 2.2{\,\tiny$\pm$\,3.8} & 7.8{\,\tiny$\pm$\,1.9} \\
        Place cake in tupperware with a hot dog & 7.8{\,\tiny$\pm$\,7.7} & 0.0{\,\tiny$\pm$\,0.0} & \underline{40.0}{\,\tiny$\pm$\,5.8} & 0.0{\,\tiny$\pm$\,0.0} & 38.9{\,\tiny$\pm$\,6.9} & 15.6{\,\tiny$\pm$\,9.6} & \textbf{53.3}{\,\tiny$\pm$\,8.8} \\
        Place bar soap in sink & \textbf{43.3}{\,\tiny$\pm$\,5.8} & 3.3{\,\tiny$\pm$\,0.0} & 22.2{\,\tiny$\pm$\,6.9} & 0.0{\,\tiny$\pm$\,0.0} & 20.0{\,\tiny$\pm$\,8.8} & \underline{32.2}{\,\tiny$\pm$\,8.4} & \underline{32.2}{\,\tiny$\pm$\,13.5} \\
        Place bread in stand mixer bowl & 37.8{\,\tiny$\pm$\,15.8} & 36.7{\,\tiny$\pm$\,0.0} & 20.0{\,\tiny$\pm$\,5.8} & 0.0{\,\tiny$\pm$\,0.0} & 53.3{\,\tiny$\pm$\,3.3} & \underline{75.6}{\,\tiny$\pm$\,1.9} & \textbf{85.6}{\,\tiny$\pm$\,5.1} \\
        Move lime from pan to plate & \textbf{93.3}{\,\tiny$\pm$\,6.7} & 46.7{\,\tiny$\pm$\,0.0} & 13.3{\,\tiny$\pm$\,3.3} & 0.0{\,\tiny$\pm$\,0.0} & 53.3{\,\tiny$\pm$\,8.8} & 74.4{\,\tiny$\pm$\,5.1} & \underline{75.6}{\,\tiny$\pm$\,5.1} \\
        Move toasted item to plate & 4.4{\,\tiny$\pm$\,1.9} & \underline{13.3}{\,\tiny$\pm$\,0.0} & \underline{13.3}{\,\tiny$\pm$\,3.3} & 0.0{\,\tiny$\pm$\,0.0} & \textbf{15.6}{\,\tiny$\pm$\,10.2} & 11.1{\,\tiny$\pm$\,1.9} & 10.0{\,\tiny$\pm$\,3.3} \\
        Move avocado from cabinet to counter & 72.2{\,\tiny$\pm$\,3.8} & 10.0{\,\tiny$\pm$\,0.0} & 48.9{\,\tiny$\pm$\,11.7} & 0.0{\,\tiny$\pm$\,0.0} & 47.8{\,\tiny$\pm$\,1.9} & \underline{75.6}{\,\tiny$\pm$\,5.1} & \textbf{88.9}{\,\tiny$\pm$\,6.9} \\
        Place cinnamon in cabinet & 27.8{\,\tiny$\pm$\,7.7} & 26.7{\,\tiny$\pm$\,0.0} & 20.0{\,\tiny$\pm$\,5.8} & 0.0{\,\tiny$\pm$\,0.0} & 23.3{\,\tiny$\pm$\,6.7} & \underline{31.1}{\,\tiny$\pm$\,5.1} & \textbf{51.1}{\,\tiny$\pm$\,8.4} \\
        Move lime from fridge drawer to shelf & 44.4{\,\tiny$\pm$\,6.9} & 26.7{\,\tiny$\pm$\,0.0} & 23.3{\,\tiny$\pm$\,5.8} & 0.0{\,\tiny$\pm$\,0.0} & 42.2{\,\tiny$\pm$\,10.2} & \underline{56.7}{\,\tiny$\pm$\,8.8} & \textbf{72.2}{\,\tiny$\pm$\,8.4} \\
        \midrule
        \rowcolor{grpbg}\textit{Seen-task average} & 38.2{\,\tiny$\pm$\,4.5} & 16.3{\,\tiny$\pm$\,0.0} & 24.1{\,\tiny$\pm$\,1.1} & 0.0{\,\tiny$\pm$\,0.0} & 32.7{\,\tiny$\pm$\,1.9} & \underline{42.1}{\,\tiny$\pm$\,0.8} & \cellcolor{stbg}\textbf{52.1}{\,\tiny$\pm$\,3.3} \\
        \bottomrule
    \end{tabular}}
\end{table*}

\subsubsection{Temporal alignment attention loss}
We supervise the model's attention over the demonstration chunks with the
alignment matrix. For an observation in trajectory chunk $i$, let $q^{(l)}$ be the
attention that its current image tokens pay to the demonstration chunks at layer $l$, normalized over the chunks, and $p_i$ the $i$-th
row of the alignment matrix, which serves as its target. The phase loss matches
$q^{(l)}$ to $p_i$ with the KL divergence~\cite{kullback1951information} over the
first $N_l=17$ layers. This loss constrains only how the attention is divided among the chunks and does not ensure that the demonstration is attended at all. The mass loss therefore penalizes a total demonstration
attention $w$ below a floor $\rho=0.5$ at the last supervised layer.
\begin{equation}
 \begin{aligned}
 \mathcal L_{\mathrm{phase}}
 &= \frac{1}{N_l}\sum_{l=1}^{N_l}D_{\mathrm{KL}}\big(p_i\,\|\,q^{(l)}\big),\\
 \mathcal L_{\mathrm{mass}} &= \max\big(0,\rho-w\big)^2.
 \end{aligned}
 \label{eq:temporal_losses}
\end{equation}

\subsection{Motion-Guided Perception}
\label{sec:motion_guided_perception}

\subsubsection{Optical flow and patch motion targets}
The interaction concentrates in regions of motion, so we locate them with optical
flow. For each demonstration chunk, frozen RAFT~\cite{teed2020raft}
estimates the flow between its first frame and the next consecutive frame in the
left and right external cameras (Fig.~\ref{fig:overview-motion}); the wrist camera supplies RGB features
only. Thresholding the flow magnitude at 0.5 pixels gives a binary motion mask
$B(x)\in\{0,1\}$ that separates the moving robot arm and manipulated object from
the static background. The mask undergoes the same transformations as the image, and the
fraction of moving pixels in image patch $P_j$ defines its motion target
$M_j=|P_j|^{-1}\sum_{x\in P_j}B(x)$.

\subsubsection{Motion-guided attention loss}
The motion targets guide how each demonstration frame is visually encoded
(Sec.~\ref{sec:architecture}). Let $\alpha_{nj}$ be the attention of visual query
$n$ on patch $j$ in the first cross-attention layer of the frame encoder, averaged
over heads. Weighting $M_j$ by this
attention gives the motion score $\mu_n$, the share of the query's attention
that falls on moving regions. Frames in which almost no or almost all pixels move are skipped, since the mask is
uninformative for them. The loss maximizes the log motion score, so
that each of the $N=4$ queries attends to moving regions, and is averaged over
the remaining frames.
\begin{equation}
 \mathcal L_{\mathrm{motion}}=-\frac{1}{N}\sum_{n=1}^{N}\log\mu_n,\qquad
 \mu_n=\sum_j\alpha_{nj}M_j .
 \label{eq:motion_loss}
\end{equation}

\endgroup

\subsection{Action Prediction and Training}

The action expert (Fig.~\ref{fig:st_icl_overview}(c)) is trained with flow
matching~\cite{lipman2023flowmatching}. With the noisy action chunk
$A^\tau=(1-\tau)A+\tau\epsilon$, where $A$ is the recorded action chunk,
$\epsilon\sim\mathcal N(0,I)$, and $\tau\in[0,1]$, it predicts the velocity
$\epsilon-A$ conditioned on the observation, instruction, and demonstration:
\begin{equation}
 \mathcal L_{\mathrm{FM}}
 =\mathbb E_{\tau,A,\epsilon}\,\big\|v_\theta(A^\tau,\tau\mid o_t,\ell,\mathcal D)-(\epsilon-A)\big\|^2.
 \label{eq:action_flow}
\end{equation}
The total loss adds the
temporal and motion terms, weighted by $\lambda_t=10^{-4}$ and $\lambda_s=10^{-3}$:
\begin{equation}
 \mathcal L=\mathcal L_{\mathrm{FM}}
   +\lambda_t(\mathcal L_{\mathrm{phase}}+\mathcal L_{\mathrm{mass}})
   +\lambda_s\mathcal L_{\mathrm{motion}} .
 \label{eq:training_objective}
\end{equation}
Both auxiliary terms are used only in training; inference requires neither the alignment matrix nor optical flow.

\section{Experiments}
\label{sec:experiments}

\begingroup
\makeatletter
\renewcommand{\thesubsubsectiondis}{(\Roman{subsubsection})}
\renewcommand{\subsubsection}{\@startsection{subsubsection}{3}{0pt}%
  {-1.5ex plus -.3ex}{.55ex}{\normalfont\normalsize\bfseries}}
\makeatother

\subsection{Evaluation Tasks}
\label{sec:robocasa_icl}

We build RoboCasa-ICL on RoboCasa~\cite{robocasa} by varying the manipulated object
and the placement target in manipulation tasks. The 10 training tasks are the seen
tasks, and the 20 unseen tasks form two groups of 10. Group~A tests new pairings of
categories seen in the 10 training tasks (e.g., cheese and tupperware, which never
appear together in training). Group~B introduces either an unseen manipulated object
or an unseen placement target. For each task, we
randomize the initial placements within a fixed work area and independently replay a
reference trajectory from each initial state to verify that it reaches the task
goal. For each task, we record one demonstration outside the evaluation scenes, and
the policy receives this same demonstration in every evaluation scene of the task.

\begin{table*}[t]
    \centering
    \vspace*{5pt}
    \scriptsize
    \setlength{\tabcolsep}{3.2pt}
    \renewcommand{\arraystretch}{1.55}
    \setlength{\aboverulesep}{0pt}\setlength{\belowrulesep}{0pt}
    \caption{Success rates (\%) on the 20 unseen tasks of RoboCasa-ICL (mean $\pm$ SD across three evaluation seeds). Zero-shot VLA policies and in-context methods are trained on the 10 seen tasks only; fine-tuned VLA policies are further trained on the evaluated group. Bold and underlined entries are as in Table~\ref{tab:seen-tasks}.}
    \label{tab:main}
\providecolor{stbg}{gray}{0.92}
\providecolor{grpbg}{gray}{0.955}
    \resizebox{\textwidth}{!}{%
    \begin{tabular}{lccccccccc>{\columncolor{stbg}}c}
        \toprule
        \rule{0pt}{3.2ex}& \multicolumn{6}{c}{\textit{VLA policies}} & \multicolumn{4}{c}{\textit{In-context learning methods}} \\[0.4ex]
        \cmidrule(lr){2-7}\cmidrule(l){8-11}
        \rule[-1.2ex]{0pt}{7.4ex}Task & \shortstack{$\pi_{0.5}$~\cite{pi05}\\zero-shot} & \shortstack{$\pi_{0.5}$~\cite{pi05}\\fine-tuned} & \shortstack{OpenVLA-OFT~\cite{kim2025oft}\\[0.35ex]zero-shot} & \shortstack{OpenVLA-OFT~\cite{kim2025oft}\\[0.35ex]fine-tuned} & \shortstack{GR00T N1.7~\cite{grootn17model}\\[0.35ex]zero-shot} & \shortstack{GR00T N1.7~\cite{grootn17model}\\[0.35ex]fine-tuned} & ICRT~\cite{icrt} & BPP~\cite{bpp} & ContextFlow~\cite{contextflow} & \shortstack{\textbf{ST-ICL}\\\textbf{(ours)}} \\
        \midrule
        \rowcolor{grpbg}\multicolumn{10}{l}{\textbf{Group A}\enspace\textit{Novel compositions of seen components}} & \cellcolor{stbg} \\
        Place cheese in tupperware & \underline{30.0}{\,\tiny$\pm$\,8.8} & 21.1{\,\tiny$\pm$\,6.9} & 0.0{\,\tiny$\pm$\,0.0} & 0.0{\,\tiny$\pm$\,0.0} & 0.0{\,\tiny$\pm$\,0.0} & 15.6{\,\tiny$\pm$\,6.9} & 0.0{\,\tiny$\pm$\,0.0} & 3.3{\,\tiny$\pm$\,3.3} & 8.9{\,\tiny$\pm$\,1.9} & \textbf{41.1}{\,\tiny$\pm$\,5.1} \\
        Place avocado in bowl & \textbf{28.9}{\,\tiny$\pm$\,6.9} & 10.0{\,\tiny$\pm$\,3.3} & 0.0{\,\tiny$\pm$\,0.0} & 10.0{\,\tiny$\pm$\,0.0} & 6.7{\,\tiny$\pm$\,6.7} & 20.0{\,\tiny$\pm$\,0.0} & 0.0{\,\tiny$\pm$\,0.0} & 1.1{\,\tiny$\pm$\,1.9} & 20.0{\,\tiny$\pm$\,8.8} & \underline{26.7}{\,\tiny$\pm$\,3.3} \\
        Place cake on fridge shelf & 22.2{\,\tiny$\pm$\,3.8} & 23.3{\,\tiny$\pm$\,6.7} & 0.0{\,\tiny$\pm$\,0.0} & 10.0{\,\tiny$\pm$\,0.0} & 8.9{\,\tiny$\pm$\,5.1} & 33.3{\,\tiny$\pm$\,11.6} & 0.0{\,\tiny$\pm$\,0.0} & 1.1{\,\tiny$\pm$\,1.9} & \underline{35.6}{\,\tiny$\pm$\,8.4} & \textbf{47.8}{\,\tiny$\pm$\,15.8} \\
        Place cheese on cutting board & 21.1{\,\tiny$\pm$\,8.4} & 10.0{\,\tiny$\pm$\,3.3} & 3.3{\,\tiny$\pm$\,0.0} & 3.3{\,\tiny$\pm$\,0.0} & 5.6{\,\tiny$\pm$\,1.9} & \textbf{34.4}{\,\tiny$\pm$\,1.9} & 0.0{\,\tiny$\pm$\,0.0} & 6.7{\,\tiny$\pm$\,3.3} & 12.2{\,\tiny$\pm$\,5.1} & \underline{27.8}{\,\tiny$\pm$\,1.9} \\
        Place bread in tupperware & 10.0{\,\tiny$\pm$\,6.7} & 10.0{\,\tiny$\pm$\,6.7} & 0.0{\,\tiny$\pm$\,0.0} & 0.0{\,\tiny$\pm$\,0.0} & 10.0{\,\tiny$\pm$\,3.3} & \textbf{28.9}{\,\tiny$\pm$\,16.4} & 0.0{\,\tiny$\pm$\,0.0} & 1.1{\,\tiny$\pm$\,1.9} & 16.7{\,\tiny$\pm$\,3.3} & \underline{23.3}{\,\tiny$\pm$\,5.8} \\
        Place ice cube on fridge shelf & 12.2{\,\tiny$\pm$\,1.9} & \underline{17.8}{\,\tiny$\pm$\,1.9} & 0.0{\,\tiny$\pm$\,0.0} & 6.7{\,\tiny$\pm$\,0.0} & 0.0{\,\tiny$\pm$\,0.0} & \textbf{30.0}{\,\tiny$\pm$\,6.7} & 0.0{\,\tiny$\pm$\,0.0} & 1.1{\,\tiny$\pm$\,1.9} & 13.3{\,\tiny$\pm$\,5.8} & \underline{17.8}{\,\tiny$\pm$\,1.9} \\
        Place lime in bowl & 15.6{\,\tiny$\pm$\,5.1} & 16.7{\,\tiny$\pm$\,3.3} & 3.3{\,\tiny$\pm$\,0.0} & 0.0{\,\tiny$\pm$\,0.0} & 6.7{\,\tiny$\pm$\,0.0} & \textbf{42.2}{\,\tiny$\pm$\,6.9} & 0.0{\,\tiny$\pm$\,0.0} & 2.2{\,\tiny$\pm$\,1.9} & 18.9{\,\tiny$\pm$\,6.9} & \underline{25.6}{\,\tiny$\pm$\,1.9} \\
        Place marshmallow in sink & \textbf{11.1}{\,\tiny$\pm$\,3.8} & \underline{1.1}{\,\tiny$\pm$\,1.9} & 0.0{\,\tiny$\pm$\,0.0} & 0.0{\,\tiny$\pm$\,0.0} & 0.0{\,\tiny$\pm$\,0.0} & 0.0{\,\tiny$\pm$\,0.0} & 0.0{\,\tiny$\pm$\,0.0} & 0.0{\,\tiny$\pm$\,0.0} & 0.0{\,\tiny$\pm$\,0.0} & 0.0{\,\tiny$\pm$\,0.0} \\
        Place bar soap on fridge shelf & 2.2{\,\tiny$\pm$\,1.9} & 28.9{\,\tiny$\pm$\,5.1} & 0.0{\,\tiny$\pm$\,0.0} & 3.3{\,\tiny$\pm$\,0.0} & 0.0{\,\tiny$\pm$\,0.0} & 15.6{\,\tiny$\pm$\,5.1} & 0.0{\,\tiny$\pm$\,0.0} & 0.0{\,\tiny$\pm$\,0.0} & \underline{38.9}{\,\tiny$\pm$\,5.1} & \textbf{41.1}{\,\tiny$\pm$\,7.7} \\
        Place bar soap in pan & 0.0{\,\tiny$\pm$\,0.0} & 4.4{\,\tiny$\pm$\,1.9} & 0.0{\,\tiny$\pm$\,0.0} & 3.3{\,\tiny$\pm$\,0.0} & 0.0{\,\tiny$\pm$\,0.0} & \textbf{30.0}{\,\tiny$\pm$\,10.0} & 0.0{\,\tiny$\pm$\,0.0} & 0.0{\,\tiny$\pm$\,0.0} & 0.0{\,\tiny$\pm$\,0.0} & \underline{20.0}{\,\tiny$\pm$\,6.7} \\
        \cmidrule(lr){1-11}
        \rowcolor{grpbg}\textit{Group A average} & 15.3{\,\tiny$\pm$\,0.9} & 14.3{\,\tiny$\pm$\,1.8} & 0.7{\,\tiny$\pm$\,0.0} & 3.7{\,\tiny$\pm$\,0.0} & 3.8{\,\tiny$\pm$\,0.8} & \underline{25.0}{\,\tiny$\pm$\,3.2} & 0.0{\,\tiny$\pm$\,0.0} & 1.7{\,\tiny$\pm$\,0.9} & 16.4{\,\tiny$\pm$\,1.3} & \cellcolor{stbg}\textbf{27.1}{\,\tiny$\pm$\,3.2} \\
        \addlinespace[3pt]
        \rowcolor{grpbg}\multicolumn{10}{l}{\textbf{Group B}\enspace\textit{Unseen object or placement-target categories}} & \cellcolor{stbg} \\
        Place pear on fridge shelf & 3.3{\,\tiny$\pm$\,0.0} & 15.6{\,\tiny$\pm$\,8.4} & 0.0{\,\tiny$\pm$\,0.0} & \underline{26.7}{\,\tiny$\pm$\,0.0} & 5.6{\,\tiny$\pm$\,1.9} & 25.6{\,\tiny$\pm$\,8.4} & 0.0{\,\tiny$\pm$\,0.0} & 6.7{\,\tiny$\pm$\,3.3} & 14.4{\,\tiny$\pm$\,3.8} & \textbf{28.9}{\,\tiny$\pm$\,3.8} \\
        Place apple on fridge shelf & 11.1{\,\tiny$\pm$\,6.9} & 14.4{\,\tiny$\pm$\,5.1} & 6.7{\,\tiny$\pm$\,0.0} & 23.3{\,\tiny$\pm$\,0.0} & 4.4{\,\tiny$\pm$\,1.9} & 16.7{\,\tiny$\pm$\,0.0} & 0.0{\,\tiny$\pm$\,0.0} & 20.0{\,\tiny$\pm$\,12.0} & \underline{27.8}{\,\tiny$\pm$\,6.9} & \textbf{34.4}{\,\tiny$\pm$\,6.9} \\
        Place tangerine on fridge shelf & 3.3{\,\tiny$\pm$\,3.3} & \underline{24.4}{\,\tiny$\pm$\,3.8} & 6.7{\,\tiny$\pm$\,0.0} & 20.0{\,\tiny$\pm$\,0.0} & 6.7{\,\tiny$\pm$\,3.3} & 16.7{\,\tiny$\pm$\,13.3} & 0.0{\,\tiny$\pm$\,0.0} & 10.0{\,\tiny$\pm$\,5.8} & 13.3{\,\tiny$\pm$\,3.3} & \textbf{26.7}{\,\tiny$\pm$\,3.3} \\
        Place tomato on cutting board & 31.1{\,\tiny$\pm$\,1.9} & 12.2{\,\tiny$\pm$\,5.1} & 16.7{\,\tiny$\pm$\,0.0} & 3.3{\,\tiny$\pm$\,0.0} & 43.3{\,\tiny$\pm$\,12.0} & 11.1{\,\tiny$\pm$\,5.1} & 0.0{\,\tiny$\pm$\,0.0} & 7.8{\,\tiny$\pm$\,1.9} & \underline{55.6}{\,\tiny$\pm$\,3.8} & \textbf{65.6}{\,\tiny$\pm$\,6.9} \\
        Place bread on oven tray & 11.1{\,\tiny$\pm$\,5.1} & 6.7{\,\tiny$\pm$\,0.0} & 0.0{\,\tiny$\pm$\,0.0} & 0.0{\,\tiny$\pm$\,0.0} & 6.7{\,\tiny$\pm$\,6.7} & \underline{22.2}{\,\tiny$\pm$\,6.9} & 0.0{\,\tiny$\pm$\,0.0} & 0.0{\,\tiny$\pm$\,0.0} & 10.0{\,\tiny$\pm$\,3.3} & \textbf{23.3}{\,\tiny$\pm$\,10.0} \\
        Place lime in basket & 7.8{\,\tiny$\pm$\,1.9} & 8.9{\,\tiny$\pm$\,6.9} & 0.0{\,\tiny$\pm$\,0.0} & 0.0{\,\tiny$\pm$\,0.0} & 3.3{\,\tiny$\pm$\,0.0} & \textbf{27.8}{\,\tiny$\pm$\,1.9} & 0.0{\,\tiny$\pm$\,0.0} & 0.0{\,\tiny$\pm$\,0.0} & 0.0{\,\tiny$\pm$\,0.0} & \underline{10.0}{\,\tiny$\pm$\,0.0} \\
        Place avocado in colander & 15.6{\,\tiny$\pm$\,1.9} & 11.1{\,\tiny$\pm$\,7.7} & 0.0{\,\tiny$\pm$\,0.0} & 3.3{\,\tiny$\pm$\,0.0} & 14.4{\,\tiny$\pm$\,1.9} & \underline{28.9}{\,\tiny$\pm$\,1.9} & 0.0{\,\tiny$\pm$\,0.0} & 0.0{\,\tiny$\pm$\,0.0} & 10.0{\,\tiny$\pm$\,3.3} & \textbf{37.8}{\,\tiny$\pm$\,5.1} \\
        Place onion in tupperware & \underline{55.6}{\,\tiny$\pm$\,7.7} & 6.7{\,\tiny$\pm$\,3.3} & 0.0{\,\tiny$\pm$\,0.0} & 0.0{\,\tiny$\pm$\,0.0} & 2.2{\,\tiny$\pm$\,1.9} & 21.1{\,\tiny$\pm$\,3.9} & 0.0{\,\tiny$\pm$\,0.0} & 1.1{\,\tiny$\pm$\,1.9} & 7.8{\,\tiny$\pm$\,5.1} & \textbf{67.8}{\,\tiny$\pm$\,10.2} \\
        Place marshmallow in mug & 0.0{\,\tiny$\pm$\,0.0} & 0.0{\,\tiny$\pm$\,0.0} & 0.0{\,\tiny$\pm$\,0.0} & 0.0{\,\tiny$\pm$\,0.0} & 0.0{\,\tiny$\pm$\,0.0} & \textbf{2.2}{\,\tiny$\pm$\,3.9} & 0.0{\,\tiny$\pm$\,0.0} & 0.0{\,\tiny$\pm$\,0.0} & 0.0{\,\tiny$\pm$\,0.0} & 0.0{\,\tiny$\pm$\,0.0} \\
        Place cinnamon in pot & \textbf{37.8}{\,\tiny$\pm$\,5.1} & 1.1{\,\tiny$\pm$\,1.9} & 0.0{\,\tiny$\pm$\,0.0} & \underline{20.0}{\,\tiny$\pm$\,0.0} & 0.0{\,\tiny$\pm$\,0.0} & 10.0{\,\tiny$\pm$\,0.0} & 0.0{\,\tiny$\pm$\,0.0} & 1.1{\,\tiny$\pm$\,1.9} & 0.0{\,\tiny$\pm$\,0.0} & 12.2{\,\tiny$\pm$\,9.6} \\
        \cmidrule(lr){1-11}
        \rowcolor{grpbg}\textit{Group B average} & 17.7{\,\tiny$\pm$\,1.5} & 10.1{\,\tiny$\pm$\,1.6} & 3.0{\,\tiny$\pm$\,0.0} & 9.7{\,\tiny$\pm$\,0.0} & 8.7{\,\tiny$\pm$\,2.2} & \underline{18.2}{\,\tiny$\pm$\,1.0} & 0.0{\,\tiny$\pm$\,0.0} & 4.7{\,\tiny$\pm$\,2.1} & 13.9{\,\tiny$\pm$\,0.5} & \cellcolor{stbg}\textbf{30.7}{\,\tiny$\pm$\,2.3} \\
        \midrule
        \rowcolor{grpbg}\textit{Overall average} & 16.5{\,\tiny$\pm$\,1.2} & 12.2{\,\tiny$\pm$\,0.9} & 1.8{\,\tiny$\pm$\,0.0} & 6.7{\,\tiny$\pm$\,0.0} & 6.2{\,\tiny$\pm$\,1.3} & \underline{21.6}{\,\tiny$\pm$\,2.0} & 0.0{\,\tiny$\pm$\,0.0} & 3.2{\,\tiny$\pm$\,0.9} & 15.2{\,\tiny$\pm$\,0.9} & \cellcolor{stbg}\textbf{28.9}{\,\tiny$\pm$\,1.3} \\
        \bottomrule
    \end{tabular}}
\end{table*}

\subsection{Experimental Setup}
\subsubsection{Training Settings}
In simulation, all methods are trained on the same 10 seen tasks with 50
demonstrations per task. ST-ICL pairs each training trajectory with a different
demonstration of the same instruction and is trained with the Temporal Alignment and
Motion-Guided Perception objectives of Secs.~\ref{sec:temporal_alignment}
and~\ref{sec:motion_guided_perception}. ST-ICL is trained for 20,000 steps with a
batch size of 32, using AdamW with a 1,000-step warmup to a peak learning rate of
$2.5\times10^{-5}$ followed by cosine decay to $2.5\times10^{-6}$. All methods are
trained on $4\times$H100 GPUs.

\subsubsection{Baseline Methods}
We compare ST-ICL with the in-context methods ICRT~\cite{icrt}, Behavior Prompting
Policy (BPP)~\cite{bpp}, and ContextFlow~\cite{contextflow}. We also evaluate the
state-of-the-art VLA policies $\pi_{0.5}$~\cite{pi05},
OpenVLA-OFT~\cite{kim2025oft}, and GR00T~N1.7~\cite{grootn17model} in two settings.
In the zero-shot setting, we first train each model on the 10 seen tasks and then
evaluate this checkpoint directly on the unseen tasks, without any further
adaptation. In the fine-tuning setting, we instead continue training the 20,000-step
checkpoint separately on the Group~A and Group~B tasks, using 50 demonstrations per
task for 10,000 training steps, and evaluate each model on its own group. The
fine-tuned policies thus learn from 50 demonstrations of each unseen task, whereas
in-context methods receive only one at test time.

\subsubsection{Evaluation Metrics}
On the seen tasks and the unseen Group~A and Group~B tasks
(Tables~\ref{tab:seen-tasks} and~\ref{tab:main}), we evaluate each task 30 times
under each of three evaluation seeds, i.e., 90 episodes per task and method.
Success rates are averaged over tasks, and we report the mean and standard
deviation across seeds. All methods are evaluated with the same scenes,
instructions, and test-time demonstration. On the seen tasks, the evaluation
scenes are not used in training.

\subsection{Simulation Results}
\label{sec:experimental_results}
\begin{figure*}[!t]
    \centering
    \vspace*{5pt}
    \includegraphics[width=\textwidth]{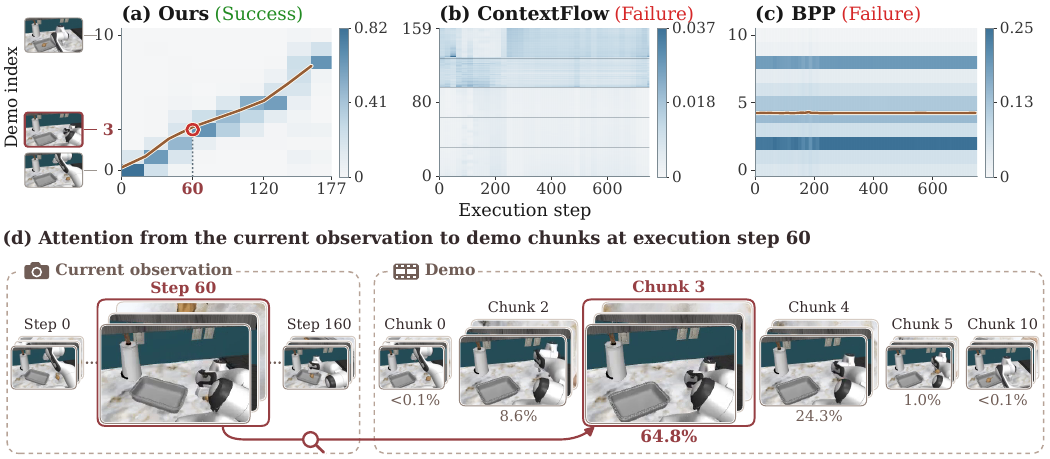}
    \caption{Attention from the current observation to the demonstration during onion placement. (a)--(c) Attention over execution steps for ST-ICL, ContextFlow, and BPP, each on its own color scale. The vertical axis indexes demonstration chunks in (a), compressed context slots in (b), and temporal tokens in (c); the copper curve is the attention-weighted mean index. The attention of ST-ICL advances along the demonstration as the task progresses and the episode succeeds, whereas the two baselines fail and their attention shows no such progression. (d) At step 60, ST-ICL attends most to the chunk showing the gripper beside the onion (chunk 3, 64.8\%), as in the current observation, and assigns most of the remaining attention to the neighboring chunks 2 and 4.}
    \label{fig:demo_attention_match}
\end{figure*}

\begin{figure}[!t]
    \centering
    \vspace*{5pt}
    \includegraphics[width=\columnwidth]{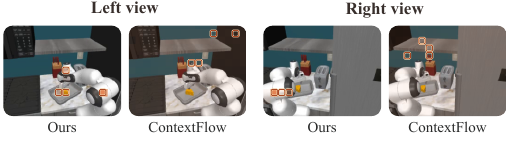}
    \caption{Visual attention on the same cheese-placement frame in the left and right external views, for ST-ICL (Ours) and ContextFlow. With motion supervision, ST-ICL concentrates on the informative moving regions around the arm and gripper, whereas ContextFlow scatters over the static background. Outlines mark the highest-weight patches, and opacity indicates attention strength on the same scale for both methods.}
    \label{fig:flow_supervised_spatial_attention}
\end{figure}

\subsubsection{Seen Task Results}
On the seen tasks, ST-ICL reaches an average success rate of 52.1\%, compared with
42.1\% for ContextFlow, 38.2\% for $\pi_{0.5}$, and 32.7\% for BPP
(Table~\ref{tab:seen-tasks}). The other VLA policies, OpenVLA-OFT and GR00T~N1.7,
reach 16.3\% and 24.1\%, and ICRT completes no task. The 10.0-point gap to
ContextFlow is well above the 3.3-point standard deviation of ST-ICL across
evaluation seeds.

ST-ICL has the highest success rate on five of the 10 tasks, with the largest gains
over ContextFlow on placing a cake in tupperware with a hot dog (53.3\% versus
15.6\%) and placing cinnamon in the cabinet (51.1\% versus 31.1\%). It also ranks second on three additional tasks, placing among the top two
methods on eight of the 10 seen tasks.
Overall, ST-ICL achieves the best seen-task average among all compared methods,
which indicates that it exploits the demonstration more effectively than the other
in-context methods and also compares favorably with the VLA policies.

\subsubsection{Unseen Task Results}
On the unseen tasks, ST-ICL reaches an average success rate of 28.9\%, compared with
21.6\% for the strongest baseline, fine-tuned GR00T~N1.7, and 15.2\% for ContextFlow
(Table~\ref{tab:main}). It is the best method in both groups: 27.1\% in Group~A
against 25.0\% for fine-tuned GR00T~N1.7, and 30.7\% in Group~B against 18.2\%. ST-ICL outperforms fine-tuned GR00T~N1.7 by 2.1 points in Group~A and
12.5 points in Group~B using a single demonstration without fine-tuning. ST-ICL has the highest success rate on 10 of the 20 tasks,
seven of them in Group~B.

Fine-tuning a policy on each group does not help consistently. It improves
GR00T~N1.7 the most (3.8\% to 25.0\% in Group~A, 8.7\% to 18.2\% in Group~B) and
OpenVLA-OFT in both groups, but lowers $\pi_{0.5}$ from 17.7\% to 10.1\% in Group~B
and slightly in Group~A. ST-ICL exceeds every fine-tuned policy in both groups.
Among the in-context baselines, ContextFlow is the strongest; BPP stays below 5\%
and ICRT completes no task. ContextFlow exceeds zero-shot $\pi_{0.5}$ only in
Group~A, whereas ST-ICL exceeds it in both groups. Overall, ST-ICL is the best
method in both groups, which indicates that its use of the demonstration carries
over to novel compositions and unseen objects or placement targets without
task-specific fine-tuning.

\begin{figure*}[!t]
    \centering
    \vspace*{5pt}
    \includegraphics[width=0.98\textwidth]{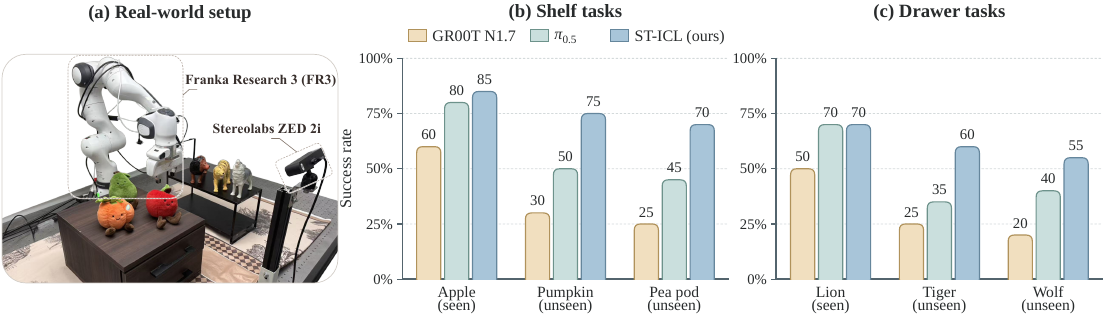}
    \caption{Real-world experiments. (a) Setup with the Franka Research~3 arm, the Stereolabs ZED 2i camera, and the task objects. (b), (c) Success rates of $\pi_{0.5}$, GR00T N1.7, and ST-ICL on shelf and drawer placement, 20 trials per task. Only the apple and lion tasks are seen in training; the gap between ST-ICL and the baselines is largest on the four unseen tasks.}
    \label{fig:franka_real_world}
\end{figure*}

\subsection{Ablation Studies}
\label{sec:ablation_studies}
\subsubsection{Temporal and Spatial Supervision}
To examine the contribution of Temporal Alignment and Motion-Guided Perception, we
train three additional variants with all other settings unchanged
(Table~\ref{tab:ablation}): one without Temporal Alignment, which removes the phase
and mass losses in Eq.~\eqref{eq:temporal_losses}, one without Motion-Guided
Perception, which removes the motion loss in Eq.~\eqref{eq:motion_loss}, and one
without both. Removing both lowers the overall success rate from 28.9\% to 23.1\%,
and removing either one alone lowers it to 24.4\%. The two single-objective variants degrade different groups: without Temporal
Alignment, the success rate on Group~A decreases from 27.1\% to 21.2\% (by 3.0
points on Group~B), and without Motion-Guided Perception, it decreases on Group~B
from 30.7\% to 22.9\% (by 1.2 points on Group~A). Either objective alone adds only 1.3 points over the variant
without both, whereas the two together add 5.8 points. The two objectives thus
complement each other, and the full ST-ICL is the best in both groups.

\begin{table}[!t]
    \centering
    \footnotesize
    \setlength{\tabcolsep}{3.2pt}
    \renewcommand{\arraystretch}{1.4}
    \setlength{\aboverulesep}{0pt}\setlength{\belowrulesep}{0pt}
    \caption{Ablation of Temporal Alignment and Motion-Guided Perception on the 20 unseen tasks (mean $\pm$ SD across three evaluation seeds).}
    \label{tab:ablation}
    \resizebox{\columnwidth}{!}{%
    \begin{tabular}{lccccc}
        \toprule
        & \multicolumn{2}{c}{Components} & \multicolumn{3}{c}{Success rate (\%)} \\
        \cmidrule(lr){2-3}\cmidrule(l){4-6}
        Variant & Temporal & Spatial & Group A & Group B & Overall \\
        \midrule
        w/o both & \xmark & \xmark & 23.78{\,\tiny$\pm$\,3.42} & 22.44{\,\tiny$\pm$\,1.71} & 23.11{\,\tiny$\pm$\,1.86} \\
        w/o temporal & \xmark & \cmark & 21.22{\,\tiny$\pm$\,0.38} & \underline{27.67}{\,\tiny$\pm$\,0.58} & \underline{24.44}{\,\tiny$\pm$\,0.10} \\
        w/o spatial & \cmark & \xmark & \underline{25.89}{\,\tiny$\pm$\,1.17} & 22.89{\,\tiny$\pm$\,1.02} & 24.39{\,\tiny$\pm$\,0.10} \\
        \midrule
        \rowcolor{stbg}\textbf{ST-ICL (full)} & \cmark & \cmark & \textbf{27.11}{\,\tiny$\pm$\,3.20} & \textbf{30.67}{\,\tiny$\pm$\,2.33} & \textbf{28.89}{\,\tiny$\pm$\,1.26} \\
        \bottomrule
    \end{tabular}}
\end{table}

In the onion-placement example, ST-ICL attends most strongly to the demonstration
chunk showing the same stage and shifts to later chunks as placement is completed
(Fig.~\ref{fig:demo_attention_match}), whereas BPP favors a single temporal token
and ContextFlow's compressed slots have no temporal order.
Figure~\ref{fig:flow_supervised_spatial_attention} compares the two policies on the
same demonstration frame. In the right view, ContextFlow highlights the static
background above the gripper.

\subsubsection{Demonstration Composition}
We compare the full model with three variants that omit the demonstrated actions,
proprioceptive states, or both (Table~\ref{tab:demo-modalities}). The full model
achieves the highest success rate in each group, averaging 28.9\% overall. Removing
actions lowers the overall success rate to 21.6\%, and removing proprioceptive
states lowers it to 21.3\%. With RGB, adding actions yields a higher success rate
than adding states in Group~A (23.3\% versus 21.9\%), while adding states performs
better in Group~B (21.3\% versus 19.3\%). Omitting both actions and proprioceptive states (RGB only) lowers the
overall success rate to 16.7\%, confirming that kinematic demonstration signals
provide essential complementary information beyond visual appearance.

\begin{table}[!t]
    \centering
    \footnotesize
    \setlength{\tabcolsep}{3.2pt}
    \renewcommand{\arraystretch}{1.4}
    \setlength{\aboverulesep}{0pt}\setlength{\belowrulesep}{0pt}
    \caption{Ablation of demonstration inputs on the 20 unseen tasks (mean $\pm$ SD across three evaluation seeds).}
    \label{tab:demo-modalities}
    \resizebox{\columnwidth}{!}{%
    \begin{tabular}{lccccc}
        \toprule
        & \multicolumn{2}{c}{Demonstration inputs} & \multicolumn{3}{c}{Success rate (\%)} \\
        \cmidrule(lr){2-3}\cmidrule(l){4-6}
        Variant & Action & Proprio & Group A & Group B & Overall \\
        \midrule
        RGB only & \xmark & \xmark & 18.56{\,\tiny$\pm$\,0.84} & 14.89{\,\tiny$\pm$\,2.71} & 16.72{\,\tiny$\pm$\,1.69} \\
        + action & \cmark & \xmark & \underline{23.33}{\,\tiny$\pm$\,1.53} & 19.33{\,\tiny$\pm$\,1.67} & 21.33{\,\tiny$\pm$\,1.30} \\
        + proprio & \xmark & \cmark & 21.89{\,\tiny$\pm$\,1.68} & \underline{21.33}{\,\tiny$\pm$\,0.88} & \underline{21.61}{\,\tiny$\pm$\,0.98} \\
        \midrule
        \rowcolor{stbg}\textbf{ST-ICL (full)} & \cmark & \cmark & \textbf{27.11}{\,\tiny$\pm$\,3.20} & \textbf{30.67}{\,\tiny$\pm$\,2.33} & \textbf{28.89}{\,\tiny$\pm$\,1.26} \\
        \bottomrule
    \end{tabular}}
\end{table}

\subsection{Real-World Experiments}
\label{sec:real_world}
\subsubsection{Experimental Setup}
We use a Franka Research~3 arm with a fixed overhead Stereolabs ZED~2i camera
(Fig.~\ref{fig:franka_real_world}a). We design shelf tasks and drawer tasks. For
each task family, all policies are trained on one task with 50 demonstrations:
placing the apple on the shelf and placing the lion in the drawer. They are
evaluated on these two seen tasks and on four unseen tasks that place a new object
on the shelf (the pumpkin and the pea pod) or in the drawer (the tiger and the
wolf). As in simulation, ST-ICL receives one demonstration of the evaluated task
as context. A trial succeeds if the object is fully placed at its destination and
released by the gripper. We compare ST-ICL with $\pi_{0.5}$ and GR00T~N1.7, and
run 20 trials for each task, 120 trials in total per policy.

\subsubsection{Performance Comparison}
ST-ICL reaches an average success rate of 65.0\% on the four unseen tasks, compared
with 42.5\% for $\pi_{0.5}$ and 25.0\% for GR00T~N1.7
(Fig.~\ref{fig:franka_real_world}b--c). On the two seen tasks, ST-ICL and
$\pi_{0.5}$ perform similarly (77.5\% versus 75.0\%), and both exceed GR00T~N1.7
(55.0\%). ST-ICL outperforms both baselines on every unseen task, by at least 15
percentage points over $\pi_{0.5}$ and at least 35 over GR00T~N1.7. The largest gap
to $\pi_{0.5}$, 25 points, is on the pumpkin, pea pod, and tiger tasks, and the
smallest, 15 points, is on the wolf task (55\% versus 40\%). From the seen to the
unseen tasks, the average success rate of ST-ICL decreases by 12.5 points, compared
with 32.5 points for $\pi_{0.5}$ and 30.0 points for GR00T~N1.7.
Overall, ST-ICL also performs well on the real robot, with the most pronounced advantage on the unseen tasks.
Qualitatively, ST-ICL adapts to shifted object positions and cluttered
scenes with distractor objects; attention maps and robot rollouts are provided in
the accompanying supplementary video.

\endgroup

\section{Conclusion}
\label{sec:conclusion}

In this paper, we presented ST-ICL, a spatiotemporal in-context learning approach
that supervises how a robot policy uses a single demonstration. Temporal Alignment
builds soft chunk-level correspondences from visual appearance and gripper state
with Soft-DTW and uses them to direct the policy's attention to the demonstration
chunks that match its current stage. Motion-Guided Perception uses optical flow to
preserve motion information when demonstration frames are compressed. Both
components are applied only during training. Ablations show that Temporal Alignment,
Motion-Guided Perception, and the action and proprioceptive states of the
demonstration each contribute to the performance.

We also introduced RoboCasa-ICL to evaluate in-context generalization. On
RoboCasa-ICL, ST-ICL achieves the best average success rate on both seen and unseen
tasks, exceeding VLA policies fine-tuned on the unseen tasks, and it also performs
best in real-world experiments with a Franka Research~3 arm.
Since both auxiliary objectives are used only in training, ST-ICL adds no
inference overhead and adapts directly from a single demonstration.

\IEEEtriggeratref{99}
\bibliographystyle{IEEEtran}
\bibliography{references}

\begin{thebibliography}{10}
\providecommand{\url}[1]{#1}
\csname url@rmstyle\endcsname
\providecommand{\newblock}{\relax}
\providecommand{\bibinfo}[2]{#2}
\providecommand\BIBentrySTDinterwordspacing{\spaceskip=0pt\relax}
\providecommand\BIBentryALTinterwordstretchfactor{4}
\providecommand\BIBentryALTinterwordspacing{\spaceskip=\fontdimen2\font plus
\BIBentryALTinterwordstretchfactor\fontdimen3\font minus
  \fontdimen4\font\relax}
\providecommand\BIBforeignlanguage[2]{{%
\expandafter\ifx\csname l@#1\endcsname\relax
\typeout{** WARNING: IEEEtran.bst: No hyphenation pattern has been}%
\typeout{** loaded for the language `#1'. Using the pattern for}%
\typeout{** the default language instead.}%
\else
\language=\csname l@#1\endcsname
\fi
#2}}

\bibitem{rt2}
B.~Zitkovich, T.~Yu, S.~Xu, P.~Xu, T.~Xiao, F.~Xia, \emph{et~al.}, ``{RT-2}:
  Vision-language-action models transfer web knowledge to robotic control,'' in
  \emph{Proceedings of the Conference on Robot Learning}, ser. Proceedings of
  Machine Learning Research, vol. 229, 2023, pp. 2165--2183.

\bibitem{openvla}
M.~J. Kim, K.~Pertsch, S.~Karamcheti, T.~Xiao, A.~Balakrishna, S.~Nair,
  \emph{et~al.}, ``{OpenVLA}: An open-source vision-language-action model,'' in
  \emph{Proceedings of the Conference on Robot Learning}, ser. Proceedings of
  Machine Learning Research, vol. 270, 2025, pp. 2679--2713.

\bibitem{pi0}
K.~Black, N.~Brown, D.~Driess, A.~Esmail, M.~R. Equi, C.~Finn, \emph{et~al.},
  ``{$\pi_0$}: A vision-language-action flow model for general robot control,''
  in \emph{Proceedings of Robotics: Science and Systems}, 2025.

\bibitem{pi05}
K.~Black, N.~Brown, J.~Darpinian, K.~Dhabalia, D.~Driess, A.~Esmail,
  \emph{et~al.}, ``{$\pi_{0.5}$}: {A} vision-language-action model with
  open-world generalization,'' in \emph{Proceedings of the Conference on Robot
  Learning}, ser. Proceedings of Machine Learning Research, vol. 305, 2025, pp.
  17--40.

\bibitem{uwm}
C.~Zhu, R.~Yu, S.~Feng, B.~Burchfiel, P.~Shah, and A.~Gupta, ``Unified world
  models: Coupling video and action diffusion for pretraining on large robotic
  datasets,'' in \emph{Proceedings of Robotics: Science and Systems}, 2025.

\bibitem{dreamzero}
S.~Ye, Y.~Ge, K.~Zheng, S.~Gao, S.~Yu, G.~Kurian, \emph{et~al.}, ``World action
  models are zero-shot policies,'' in \emph{Proceedings of the Conference on
  Robot Learning}, 2026.

\bibitem{cosmospolicy}
M.~J. Kim, Y.~Gao, T.-Y. Lin, Y.-C. Lin, Y.~Ge, G.~Lam, \emph{et~al.},
  ``{Cosmos Policy}: Fine-tuning video models for visuomotor control and
  planning,'' in \emph{International Conference on Learning Representations},
  2026, pp. 71\,531--71\,552.

\bibitem{brown2020fewshot}
T.~Brown, B.~Mann, N.~Ryder, M.~Subbiah, J.~D. Kaplan, P.~Dhariwal,
  \emph{et~al.}, ``Language models are few-shot learners,'' in \emph{Advances
  in Neural Information Processing Systems}, vol.~33, 2020, pp. 1877--1901.

\bibitem{wei2022chain}
J.~Wei, X.~Wang, D.~Schuurmans, M.~Bosma, B.~Ichter, F.~Xia, \emph{et~al.},
  ``Chain-of-thought prompting elicits reasoning in large language models,'' in
  \emph{Advances in Neural Information Processing Systems}, vol.~35, 2022, pp.
  24\,824--24\,837.

\bibitem{garg2022incontext}
S.~Garg, D.~Tsipras, P.~Liang, and G.~Valiant, ``What can transformers learn
  in-context? {A} case study of simple function classes,'' in \emph{Advances in
  Neural Information Processing Systems}, vol.~35, 2022, pp. 30\,583--30\,598.

\bibitem{finn2017oneshot}
C.~Finn, T.~Yu, T.~Zhang, P.~Abbeel, and S.~Levine, ``One-shot visual imitation
  learning via meta-learning,'' in \emph{Proceedings of the Conference on Robot
  Learning}, ser. Proceedings of Machine Learning Research, vol.~78, 2017, pp.
  357--368.

\bibitem{duan2017oneshot}
Y.~Duan, M.~Andrychowicz, B.~Stadie, J.~Ho, J.~Schneider, I.~Sutskever,
  \emph{et~al.}, ``One-shot imitation learning,'' in \emph{Advances in Neural
  Information Processing Systems}, vol.~30, 2017.

\bibitem{dasari2021transformers}
S.~Dasari and A.~Gupta, ``Transformers for one-shot visual imitation,'' in
  \emph{Proceedings of the Conference on Robot Learning}, ser. Proceedings of
  Machine Learning Research, vol. 155, 2021, pp. 2071--2084.

\bibitem{icrt}
M.~Fu, H.~Huang, G.~Datta, L.~Y. Chen, W.~Panitch, F.~Liu, \emph{et~al.},
  ``{ICRT}: In-context imitation learning via next-token prediction,'' in
  \emph{IEEE International Conference on Robotics and Automation}, 2025, pp.
  5937--5944.

\bibitem{bpp}
A.~Patel, B.~Pekarek, J.~E.~C. Hernandez, and S.~Song, ``What enables
  in-context behavior prompting for manipulation?'' arXiv:2606.30457v2, 2026.

\bibitem{contextflow}
J.~Ding, X.~Dai, R.~Herzig, N.~Hroub, J.~Mai, D.~Dai, \emph{et~al.},
  ``{ContextFlow}: In-context flow matching for robot manipulation,'' in
  \emph{European Conference on Computer Vision}, ser. Lecture Notes in Computer
  Science, vol. 17030, 2026, pp. 277--294.

\bibitem{robocasa}
S.~Nasiriany, A.~Maddukuri, L.~Zhang, A.~Parikh, A.~Lo, A.~Joshi,
  \emph{et~al.}, ``{RoboCasa}: Large-scale simulation of everyday tasks for
  generalist robots,'' in \emph{Proceedings of Robotics: Science and Systems},
  2024.

\bibitem{rtx}
A.~O'Neill, A.~Rehman, A.~Maddukuri, A.~Gupta, A.~Padalkar, A.~Lee,
  \emph{et~al.}, ``{Open X-Embodiment}: Robotic learning datasets and {RT-X}
  models,'' in \emph{IEEE International Conference on Robotics and Automation},
  2024, pp. 6892--6903.

\bibitem{geminirobotics}
{Gemini Robotics Team}, S.~Abeyruwan, J.~Ainslie, J.-B. Alayrac, M.~G. Arenas,
  T.~Armstrong, \emph{et~al.}, ``{Gemini Robotics}: Bringing {AI} into the
  physical world,'' arXiv:2503.20020, 2025.

\bibitem{grootn1}
{NVIDIA}, J.~Bjorck, F.~Casta{\~n}eda, N.~Cherniadev, X.~Da, R.~Ding,
  \emph{et~al.}, ``{GR00T N1}: An open foundation model for generalist humanoid
  robots,'' arXiv:2503.14734, 2025.

\bibitem{gr1}
H.~Wu, Y.~Jing, C.~Cheang, G.~Chen, J.~Xu, X.~Li, \emph{et~al.}, ``Unleashing
  large-scale video generative pre-training for visual robot manipulation,'' in
  \emph{International Conference on Learning Representations}, 2024, pp.
  10\,641--10\,662.

\bibitem{lingbotva}
L.~Li, Q.~Zhang, Y.~Luo, S.~Yang, R.~Wang, L.~Zhang, \emph{et~al.}, ``Causal
  world modeling for robot control,'' in \emph{Proceedings of Robotics: Science
  and Systems}, 2026.

\bibitem{covar}
L.~Yang, Y.~Bai, G.~Eskandar, F.~Shen, M.~Altillawi, D.~Chen, \emph{et~al.},
  ``{CoVAR}: Co-generation of video and action for robotic manipulation via
  multi-modal diffusion,'' in \emph{IEEE International Conference on Robotics
  and Automation}, 2026, pp. 17\,785--17\,792.

\bibitem{motus}
H.~Bi, H.~Tan, S.~Xie, Z.~Wang, S.~Huang, H.~Liu, \emph{et~al.}, ``{Motus}: A
  unified latent action world model,'' in \emph{Proceedings of the IEEE/CVF
  Conference on Computer Vision and Pattern Recognition}, 2026, pp.
  35\,101--35\,113.

\bibitem{flowwam}
Y.~Chen, P.~Li, Y.~Xu, Q.~Ma, J.~Yang, K.~Wang, \emph{et~al.}, ``{FlowWAM}:
  Optical flow as a unified action representation for world action models,''
  arXiv:2607.13017, 2026.

\bibitem{lyu2026learningskillshistoricalaction}
Q.~Lyu, J.~Dong, H.~Shen, X.~Wang, H.~Yu, B.~Liu, \emph{et~al.}, ``Learning
  skills from historical action trajectories: Action experience dictionary for
  world action models,'' arXiv:2609.40219, 2026.

\bibitem{zerowam}
J.~Zhou, Q.~Zhang, G.~Xu, C.~Fan, Y.~Zhao, R.~Wang, \emph{et~al.},
  ``{Zero-WAM}: In-context world-action modeling from human videos for
  open-ended task generalization,'' arXiv:2608.26103, 2026.

\bibitem{dwibedi2019temporal}
D.~Dwibedi, Y.~Aytar, J.~Tompson, P.~Sermanet, and A.~Zisserman, ``Temporal
  cycle-consistency learning,'' in \emph{Proceedings of the IEEE/CVF Conference
  on Computer Vision and Pattern Recognition}, 2019, pp. 1801--1810.

\bibitem{simeoni2026dinov3}
O.~Sim{\'e}oni, H.~V. Vo, M.~Seitzer, F.~Baldassarre, M.~Oquab, C.~Jose,
  \emph{et~al.}, ``{DINOv3},'' \emph{Transactions on Machine Learning
  Research}, 2026.

\bibitem{cuturi2017softdtw}
M.~Cuturi and M.~Blondel, ``Soft-{DTW}: {A} differentiable loss function for
  time-series,'' in \emph{Proceedings of the 34th International Conference on
  Machine Learning}, ser. Proceedings of Machine Learning Research, vol.~70,
  2017, pp. 894--903.

\bibitem{kim2025oft}
M.~J. Kim, C.~Finn, and P.~Liang, ``Fine-tuning vision-language-action models:
  Optimizing speed and success,'' in \emph{Proceedings of Robotics: Science and
  Systems}, 2025.

\bibitem{grootn17model}
{NVIDIA}, ``{Isaac GR00T N1.7-3B},'' Hugging Face model card, 2026.

\bibitem{kullback1951information}
S.~Kullback and R.~A. Leibler, ``On information and sufficiency,'' \emph{The
  Annals of Mathematical Statistics}, vol.~22, no.~1, pp. 79--86, 1951.

\bibitem{teed2020raft}
Z.~Teed and J.~Deng, ``{RAFT}: Recurrent all-pairs field transforms for optical
  flow,'' in \emph{European Conference on Computer Vision}, 2020, pp. 402--419.

\bibitem{lipman2023flowmatching}
Y.~Lipman, R.~T.~Q. Chen, H.~Ben-Hamu, M.~Nickel, and M.~Le, ``Flow matching
  for generative modeling,'' in \emph{International Conference on Learning
  Representations}, 2023.

\end{thebibliography}
\end{document}